\documentclass[]{fairmeta}

\usepackage{algorithm}
\usepackage{algpseudocode}
\usepackage{wrapfig}
\usepackage{enumitem}
\usepackage{fancyvrb}
\usepackage{fvextra}

\title{Thanks for Failing: Better Test-Time Search from Wrong Attempts}

\definecolor{metablue}{HTML}{0064E0}
\newcommand{\metamark}{\textcolor{metablue}{\ensuremath{\dagger}}}

\author[1,2,\metamark]{Zirui Wang}
\author[1]{Shishir G. Patil}
\author[1,3,\metamark]{Han Zhang}
\author[1,4,\metamark]{Wen Ye}
\author[1,5,\metamark]{Shixing Yu}
\author[1,2,\metamark]{Yichuan Wang}
\author[2]{Qiuyang Mang}
\author[2]{Tianyi Jin}
\author[2]{Junwei Yu}
\author[1,2,\metamark]{Jiaxin Ge}
\author[1]{Qi Qi}
\author[1]{Vishrav Chaudhary}
\author[2]{Trevor Darrell}
\author[2]{Joseph E. Gonzalez}
\author[1]{Ankit Ramchandani}

\affiliation[1]{Meta Superintelligence Labs}
\affiliation[2]{UC Berkeley}
\affiliation[3]{UCLA}
\affiliation[4]{University of Southern California}
\affiliation[5]{Cornell University}

\contribution[\metamark]{\textcolor{metablue}{\textbf{Work done at Meta}}}

\abstract{
Test-time scaling (TTS) methods are central to both LLM evaluation and post-training pipelines. They not only improve inference-time accuracy but also support rejection sampling and search- or verifier-guided trajectory generation for reinforcement learning.
For rollout generation, TTS methods can often be decomposed into two primitives: independent sampling from a shared context, and sequential sampling conditioned on previous attempts.
Recent work finds that independent sampling often outperforms sequential sampling, yet we observe that these two primitives have competing strengths. 
Independent sampling explores more diverse solutions, but cannot leverage prior failures.  
Sequential revision depends on prior failures, but becomes less diverse and is often trapped by failed reasoning. 
In this paper, we systematically study four methods to combine the predictions of independent and sequential sampling strategies. 
Through this analysis, we propose \textbf{Failure Logit Extrapolation} (\textbf{FLEx}), a simple, training-free, 
contrastive decoding algorithm that extrapolates the difference between token-level logits generated independently and sequentially. 
Across six math, coding, and instruction-following benchmarks, and eight models ranging from 4B to 235B parameters, FLEx improves solve@8 over independent sampling by 3.3pp and 11.5pp over sequential sampling on average. 
On the four mathematics benchmarks, it also increases answer diversity, measured by the fraction of unique answers, by 5.9pp; on problems that all three methods fail to solve, this diversity advantage grows to 7.3pp.
Its gains consistently increase as more failed attempts are retained in its context and as more sampling budget is provided. 
Finally, we show that FLEx directly benefits post-training pipelines. 
When used for rejection sampling, FLEx-collected trajectories result in higher downstream accuracy than independently sampled trajectories.
}

\date{\today}
\correspondence{Zirui Wang at \email{zwcolin@eecs.berkeley.edu}}

\metadata[Code]{\url{https://github.com/facebookresearch/flex}}
\metadata[Blogpost]{\url{https://zwcolin.github.io/flex}}

\begin{document}

\maketitle


\section{Introduction}
\label{sec:intro}

\begin{figure*}[t]
    \centering
    \includegraphics[width=\columnwidth]{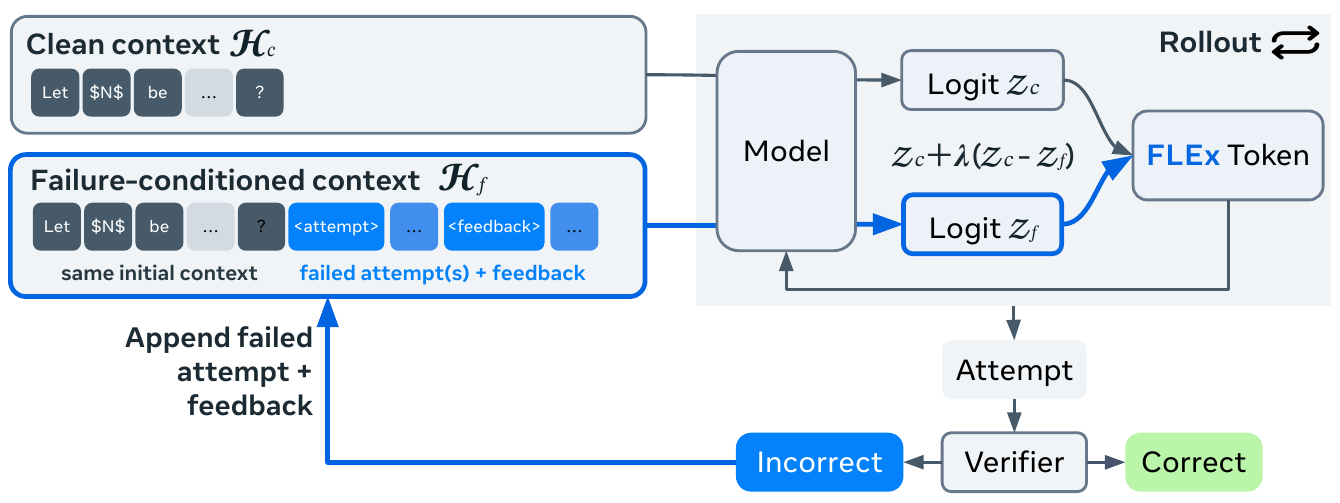}
    \caption{
    \textbf{By default, FLEx decodes a fresh attempt away from the model's own failures}. 
    The same model is run on two contexts: a clean context holding only the problem statement that resembles independent sampling, and a failure-conditioned context holding the problem plus previous failed attempt and its feedback that resembles sequential revision.
    Every token is sampled from the extrapolation of logits produced by these two contexts.
    Verified-correct attempts end the chain, while incorrect ones are appended with the feedback to the failure-conditioned context.
    Both branches share one set of model weights, so no auxiliary model is needed.
    }
    \label{fig:method}
\end{figure*}
Large language models are increasingly used to solve reasoning-intensive problems in mathematics,
  \citep{hendrycks2021measuring,balunovic2026matharena}, 
  coding, 
  \citep{merrill2026terminal}, 
  STEM,
  \citep{phan2025humanity,zhu2025probing}, 
  and open-ended optimization \citep{chan2025mle,mang2025frontiercs,ouyang2025kernelbench}.
  Although candidate solutions to these problems are often inexpensive to verify, generating them requires reasoning and iterative refinement \citep{wei2022chain,yao2023tree,besta2024graph,novikov2025alphaevolve,lange2026shinkaevolve}.
  Test-time scaling (TTS) therefore plays an increasingly important role in improving inference-time accuracy
  \citep{snell2024scaling,muennighoff2025s1}.
  The same sampling and search primitives are also central to post-training, where they generate trajectories for rejection
  sampling \citep{gulcehre2023reinforced,xiong2025minimalist} and reinforcement learning
  \citep{wu2025deepsearch,zhang2024rest,kang2025road}.

  Rollout generation largely relies on two primitives.
  \textbf{Independent sampling} (also called \textit{pass@k}) generates multiple parallel solutions from the original problem context.
  \textbf{Sequential sampling}, which we denote as \textit{rev@k}, conditions each new attempt on previous attempts and their feedback.
  Recent work finds that naïve sequential revision often underperforms independent sampling. This is because prior attempts can bias subsequent generations to similar errors \citep{cheng2026contextual}, reduce exploration
  \citep{gu2026understanding}, and reinforce existing behavior \citep{simhi2026old}.
  Independent sampling avoids this failure-induced bias, but it also cannot leverage earlier attempts
  and may repeatedly explore the same dominant reasoning modes \citep{wu2025mode,wang2025effect}.

  Our experiments expose a fundamental tension between these primitives.
  Independent sampling produces more diverse solutions, but cannot use prior failures.
  Sequential revision has access to those failures, but produces less diverse solutions and is frequently trapped by failed
  reasoning.
  The central question of this work is therefore: \emph{Can a model learn from failed experience without becoming trapped by it?}

  We systematically study four ways (\Cref{baselines}) of combining the model's predictions with and without failed attempts in context.
  This analysis leads to \textbf{Failure Logit Extrapolation (FLEx)}, a simple, training-free contrastive decoding method.
  At each decoding step, FLEx compares logits from a clean context against logits conditioned on previous failures, then
  extrapolates away from the predictive shift induced by those failures while retaining only tokens plausible under the clean
  policy.
  Unlike contrastive decoding methods that compare different models \citep{li2023contrastive}, different layers
  \citep{chuang2024dola}, or conditional and unconditional predictions \citep{ho2022classifier}, FLEx constructs its contrast
  from the model's own search history.

Across six mathematics, coding, and instruction-following benchmarks and eight models ranging from 4B to 235B parameters,
FLEx achieves the strongest average accuracy relative to both sampling primitives.
More importantly, FLEx combines and improves their complementary strengths: it uses prior failures like sequential sampling
while producing greater solution diversity than independent sampling.
Its accuracy also improves as more failures are retained and continues scaling with larger attempt budgets, demonstrating
that FLEx can continue extracting benefit from more failures.

  Sequential sampling can also be strengthened by providing richer signals, such as environmental feedback, rewards, or hints
  \citep{madaan2023self,shinn2023reflexion,gou2024critic}. 
  By passing environment feedback for competitive coding evaluations,
  we show that a simple directional generalization of FLEx can exploit this informative shift and outperform feedback-augmented sequential baselines.
  Thus, FLEx is not restricted to settings where revision is weak: its underlying contrast can also complement deliberately
  engineered sequential-sampling methods.

  Finally, we demonstrate that FLEx benefits post-training directly.
  When used to collect trajectories for rejection sampling, FLEx produces training data that yields higher downstream
  accuracy than independently sampled trajectories under matched training-token budgets.
  This connects improved test-time exploration to a practical improvement in the models trained from those rollouts. Our contributions are threefold:
\begin{itemize}[leftmargin=*]

\item We analyze the complementary strengths of independent and sequential sampling and study four ways to combine their predictions, leading to \textbf{FLEx}, a training-free method that converts failed attempts into token-level guidance without sacrificing exploration.

\item We show across eight models and six benchmarks that FLEx improves
solve@8 over independent sampling by $3.3$pp on average.
On four mathematics benchmarks, it increases answer diversity, as measured by the fraction of unique solutions, by $5.9$pp, with the diversity advantage growing to $7.3$pp on
problems that all methods fail to solve. FLEx also scales with accumulated
failures and sampling budget, and generalizes to sequential methods strengthened
by actionable feedback.

\item We show that FLEx-generated trajectories improve post-trained models using rejection-sampling: under matched training-token budgets, the all-samples setting
improves average out-of-distribution pass@8 by $8.7$pp compared to
training on independently sampled trajectories.
  \end{itemize}

\section{Failure Logit Extrapolation (FLEx)}
\label{sec:method}

We introduce the default form of \textbf{Failure Logit Extrapolation (FLEx)}, a
training-free decoding method that uses failed attempts as a negative guidance
signal for subsequent generation (\Cref{fig:method}, \Cref{alg:flex}). The method is built upon the hypothesis that
if conditioning on a failed attempt shifts the model's next-token distribution
in some direction, then extrapolating in the opposite direction may steer
generation away from the failure mode induced by that attempt. FLEx realizes
this idea by maintaining two parallel contexts and contrasting their token-level
predictions during decoding. We later consider a directional variant for
settings in which the failure-conditioned context contains sufficiently
informative corrective feedback (\Cref{app:hparams}).

\subsection{Clean and failure-conditioned Contexts}

\begin{wrapfloat}{algorithm}[22]{r}{0.45\textwidth}
\caption{\textbf{Failure Logit Extrapolation}}
\label{alg:flex}
\small

\begin{algorithmic}[1]
  \Require context $x$, model $M$, verifier $V$, guidance strength $\lambda$,
  plausibility threshold $\alpha$, attempt budget $K$

  \State $\mathcal{H}_c \gets x$
  \State $\mathcal{H}_f \gets x$

  \For{$i=1,\ldots,K$}
    \State $y^{(i)} \gets [\,]$

    \While{$y^{(i)}$ is not terminated}
      \State $z_c \gets M(\mathcal{H}_c;y^{(i)})$
      \State $z_f \gets M(\mathcal{H}_f;y^{(i)})$
      \State $z \gets z_c+\lambda(z_c-z_f)$
      \State $z \gets \operatorname{Mask}_{\alpha}(z;z_c)$
      \State $w \sim \operatorname{softmax}(z)$
      \State $y^{(i)} \gets [y^{(i)};w]$
    \EndWhile

    \State $(r^{(i)},f^{(i)}) \gets V(x,y^{(i)})$

    \If{$r^{(i)}$ is correct}
      \State \Return $y^{(i)}$
    \EndIf

    \State $\mathcal{H}_f
      \gets [\mathcal{H}_f;y^{(i)};f^{(i)}]$
  \EndFor
\end{algorithmic}
\end{wrapfloat}

Consider a problem with initial context $x$, containing the system prompt and problem statement.
FLEx maintains two copies of the context, $H_c$ and $H_f$, which denote the clean context and the failure-conditioned context respectively.
For the first attempt, the two contexts are identical, i.e., $H_c = H_f = x$, so FLEx reduces to ordinary sampling.

Suppose an attempt $y^{(1)}$ is generated and determined by a verifier to be incorrect.
For subsequent attempts, we preserve $H_c$ as the original problem context, while appending the failed attempt and its feedback to $H_f$.
For example, after the first failure, $H_f = [x; y^{(1)}; f^{(1)}]$, where $f^{(1)}$ denotes the corresponding verifier feedback.
As additional attempts fail, their trajectories and feedback are likewise accumulated in $H_f$ (e.g., $H_f = [x; y^{(1)}; f^{(1)}; y^{(2)}; f^{(2)};...;y^{(n)}; f^{(n)}]$, while $H_c$ remains unchanged (i.e., $H_c = x$).

The two contexts therefore provide useful complementary views of the same problem.
The clean context captures how the model would continue without observing prior failed attempts, while the failure-conditioned context captures how the model behaves after observing its own failed attempts.
FLEx uses this difference as a token-level signal to steer the next attempt.

\subsection{Failure Logit Extrapolation (FLEx)}

At each decoding step of an attempt, FLEx runs the same model on both contexts $H_c$ and $H_f$.
Let $\mathbf{z}_c$ and $\mathbf{z}_f$ denote the next-token logits produced from these contexts, respectively.
To steer the model generation, we construct the guided logits as $\mathbf{z}_{\textsc{flex}} = (1+\lambda)\mathbf{z}_c - \lambda\mathbf{z}_f$, where $\lambda \geq 0$ controls the strength of failure guidance.
We then sample from $\mathbf{z}_{\textsc{flex}}$ and append the sampled token to both $H_c$ and $H_f$.
Equivalently, FLEx starts from the clean prediction and moves in the direction opposite to the predictive shift induced by the failure-conditioned context.
When $\lambda=0$, FLEx reduces to ordinary sampling from the clean context; increasing $\lambda$ more strongly steers generation away from behaviors associated with observing previous failures.
This formulation allows failed attempts to influence subsequent generations without asking the model to reason directly from them.
Instead, prior failures provide an instance-specific contrastive condition whose effect on the model distribution can guide subsequent search.
Following contrastive decoding \citep{li2023contrastive}, we apply the plausibility mask $\alpha$ on $\mathbf{z}_{\textsc{flex}}$ based on a threshold relative to the top logit from $\mathbf{z}_c$.

Once the current attempt terminates, it is evaluated by the verifier.
If it succeeds, sampling stops.
If it fails, the current attempt and its feedback are added to $H_f$, and FLEx is applied again for the next revision with $H_c$ and $H_f$.
In our default setting, $H_f$ accumulates all previous failures, allowing the guidance signal to incorporate an increasingly complete history of unsuccessful searches.
When the history approaches the context limit, we randomly subsample a fixed number of prior failures; for example, retaining seven failures allows FLEx to scale to $k=256$ attempts (\Cref{fig:flex-k256-pooled}).

Unlike prior contrastive guidance methods that construct the contrast from
different models \citep{o2023contrastive, li2023contrastive}, layers \citep{chuang2024dola}, or predefined conditioning signals \citep{ho2022classifier}, FLEx constructs
it online from the same model's own failure history.

\section{Experiments}
\label{sec:exp}

We empirically study FLEx along four dimensions: whether failure-guided decoding improves sequential test-time scaling across model scales, families, and domains (\Cref{sec:scale}, \Cref{fig:main_result}, \Cref{tab:main-results}); whether FLEx explores a more diverse set of candidate solutions than independent sampling and sequential revision (\Cref{sec:scale}, \Cref{fig:novelty}); whether its gains persist as the number of attempts (\Cref{subsec:large_k}, \Cref{fig:flex-k256-pooled}) or retained failures increases (\Cref{sec:num_failures}, \Cref{fig:k-cumulative-solve}); and whether FLEx-generated trajectories improve downstream post-trained models through rejection sampling (\Cref{sec:rjs}, \Cref{tab:rjs}).

\subsection{Experimental Setup}
\label{sec:exp_setup}

\paragraph{Models:}
We evaluate the Qwen3 family \citep{yang2025qwen3} across a wide range of model scales and architectures, including 4B, 8B, 14B and 32B dense models and 30B-A3B and 235B-A22B mixture-of-experts models.
At the 8B scale, we additionally evaluate on Ministral 3 \citep{liu2026ministral} and Granite 3.3 \citep{granite2024granite} (more details in \Cref{app:models}).

\paragraph{Tasks:}
We consider three domains with programmatically verifiable outcomes.
For mathematical reasoning, we evaluate models on AIME 2025 (avg@5) \citep{dekoninck2026matharena}, AIME 2026 (avg@5) \citep{dekoninck2026matharena}, HMMT Feb 2026 (avg@5) \citep{dekoninck2026matharena} and IMO-AnswerBench \citep{luong-etal-2025-towards}, and the feedback consists only of the correctness of the answer.
For instruction following, we use the 300 examples from IFBench \citep{pyatkin2025generalizing}, and the feedback consists of a list of instruction violations.
For coding, we evaluate on the 1,055 problems in LiveCodeBench v6 \citep{jain2025livecodebench}, and the feedback consists of interpreter evaluations on the test cases (more details in \Cref{app:tasks} and \Cref{app:prompts}).

\paragraph{Baselines and metrics:}
\label{baselines}
We first compare FLEx against its two source methods: independent sampling (i.e., pass@(k)) and sequential revision (i.e., rev@(k)).
We then evaluate three baselines that combine these two sources in different ways. These baselines are in part inspired by existing or concurrent work \citep{li2023contrastive, pei2026negative}. They also serve as ablations of key FLEx design choices, including the use of instance-specific failures and the use of extrapolation.
The interpolation baseline tests whether the logits from the two sources should be interpolated rather than extrapolated.
The contrastive decoding baseline \citep{li2023contrastive} tests whether directly subtracting the two logits is sufficient, instead of extrapolating from one toward the other. We further study how its negative branch should be constructed. Specifically, we compare a fixed negative prompt (see \Cref{app:baselines} for details) against online failures produced by the model on the specific problem instance.
We report cumulative \textit{solve@8}, defined as the percentage of problems for which a method produces at least one verified solution within its first eight attempts.

\subsection{Results}
\label{sec:scale}

\begin{figure}[t]
    \centering
    \includegraphics[width=\columnwidth]{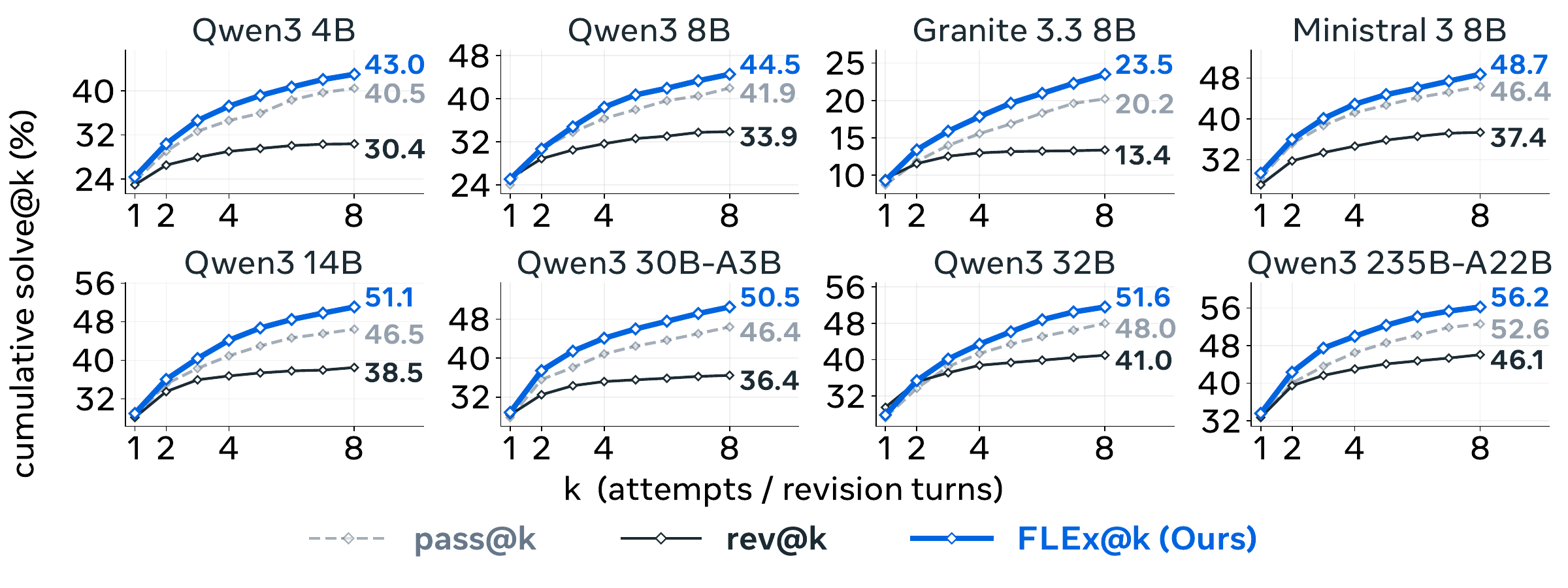}
    \vspace{-2ex}
    \caption{\textbf{Cumulative solve rate for test-time scaling among FLEx, independent sampling and sequential revision.} Averaged across 6 evaluations in 3 reasoning domains, FLEx beats both baselines at every scale, in both dense and MoE Qwen3 models, and in two other model families.}
    \label{fig:main_result}
\end{figure}
\begin{figure}[t]
    \centering
    \includegraphics[width=\columnwidth]{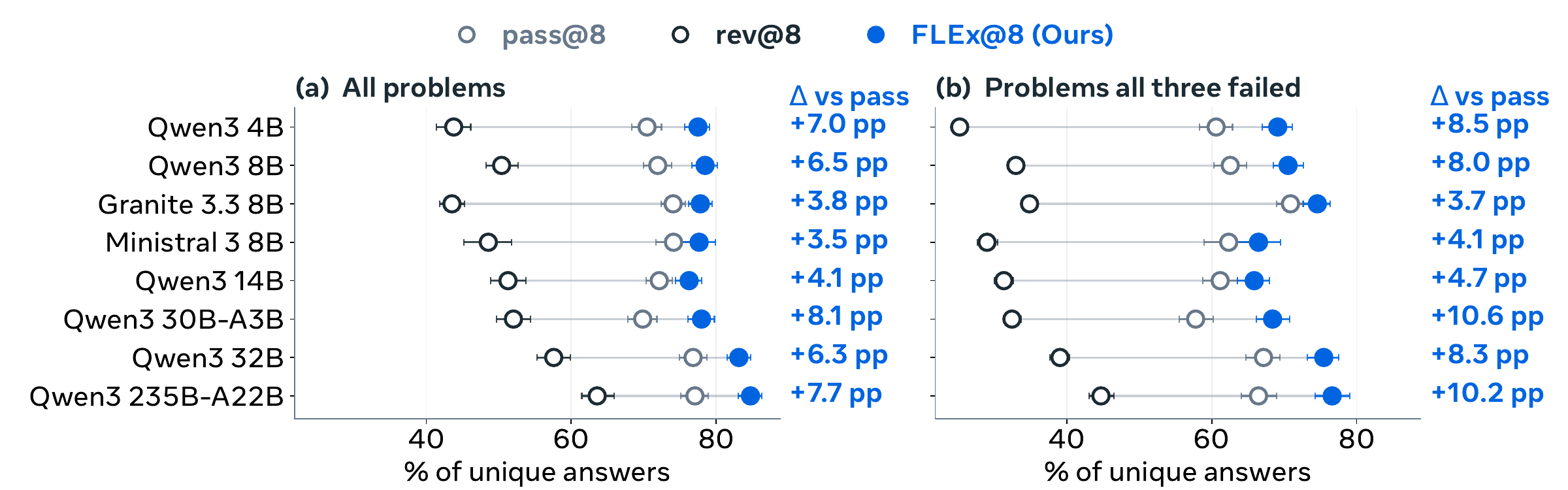}
    \vspace{-2ex}
    \caption{\textbf{Answer diversity among FLEx, independent sampling and sequential revision.} Given the same number of attempts, FLEx spends them on more distinct answers than independent sampling i.e., pass and sequential revision i.e., rev (left), and it still does so for problems all three methods cannot solve (right).}
    \label{fig:novelty}
\end{figure}
\begin{table*}[p!]
\centering
\setlength{\tabcolsep}{4.5pt}
\caption{\textbf{Test-time scaling across model sizes and families on evaluations across three domains. }
We compare independent sampling (pass), sequential revision (rev), interpolation of the two, subtractive contrastive decoding with either a fixed negative prompt or online failures, as well as FLEx.
Bold values denote the best result for each model and benchmark, and shaded rows denote FLEx. 
The final column reports the 95\% confidence interval of the sample-matched difference from independent sampling; intervals are bolded when lower bound is positive (Details in \Cref{app:metric}).
}
\vspace{-2ex}
\label{tab:main-results}

\resizebox{0.9\textwidth}{!}{%
\begin{tabular}{lclrrrrrrrr}
\toprule
\multirow{2}{*}{\textbf{Method}}
& \multirow{2}{*}{\shortstack{\textbf{Online}\\\textbf{Failures}}}
& \multirow{2}{*}{\shortstack{\textbf{Logit}\\\textbf{Operator}}}
& \multicolumn{4}{c}{\textbf{Math}}
& \multicolumn{1}{c}{\textbf{IF}}
& \multicolumn{1}{c}{\textbf{Coding}}
& \multirow{2}{*}{\textbf{Avg.}}
& \multirow{2}{*}{\shortstack{\textbf{$\Delta$ vs. Indep.}\\\textbf{95\% CI}}} \\
\cmidrule(lr){4-7}
\cmidrule(lr){8-8}
\cmidrule(lr){9-9}
&
&
&
\rotatebox[origin=c]{60}{\textbf{AIME25}}
&
\rotatebox[origin=c]{60}{\textbf{AIME26}}
&
\rotatebox[origin=c]{60}{\textbf{HMMT26}}
&
\rotatebox[origin=c]{60}{\textbf{IMO}}
&
\rotatebox[origin=c]{60}{\textbf{IFBench}}
&
\rotatebox[origin=c]{60}{\textbf{LCBv6}}
&
&
\\
\midrule

\multicolumn{11}{l}{\textbf{Qwen-3 4B}} \\
Independent Sampling
& -- & --
& 38.00 & 40.00 & 30.30 & 42.00 & 44.00 & 48.53
& 40.47 & -- \\
Sequential Revision
& -- & --
& 24.67 & 23.33 & 22.42 & 25.25 & 36.83 & 49.67
& 30.36 & [-12.98,-7.57] \\
Interpolation
& \cmark & Interpolation
& 30.67 & 30.67 & 27.88 & 32.75 & 32.33 & 46.16
& 33.41 & [-8.74,-4.89] \\
Contrastive Decoding
& \xmark & Subtraction
& 44.00 & 38.00 & 33.33 & 40.75 & 41.00 & 45.50
& 40.43 & [-1.22,+2.14] \\
Contrastive Decoding
& \cmark & Subtraction
& \textbf{45.33} & \textbf{44.67} & 33.33 & 42.25 & 44.00 & 50.05
& \textbf{43.27} & \textbf{[+0.46,+5.14]} \\
\rowcolor{metabg}
FLEx
& \cmark & Extrapolation
& 44.00 & 38.00 & \textbf{35.15} & \textbf{43.75}
& \textbf{46.00} & \textbf{51.18}
& 43.01 & \textbf{[+0.31,+4.77]} \\

\midrule

\multicolumn{11}{l}{\textbf{Granite 3.3 8B}} \\
Independent Sampling
& -- & --
& 16.00 & 11.33 & 4.24 & 22.00 & 41.67 & 26.07
& 20.22 & -- \\
Sequential Revision
& -- & --
& 6.67 & 4.00 & 3.64 & 14.75 & 33.83 & 17.35
& 13.37 & [-9.14,-4.83] \\
Interpolation
& \cmark & Interpolation
& 15.33 & 8.00 & 6.67 & 16.50 & 33.67 & 21.52
& 16.95 & [-4.99,-1.78] \\
Contrastive Decoding
& \xmark & Subtraction
& \textbf{18.67} & 12.00 & 6.67 & 22.00 & 39.67 & 24.83
& 20.64 & [-1.46,+1.83] \\
Contrastive Decoding
& \cmark & Subtraction
& 16.00 & 13.33 & 8.48 & 24.75 & \textbf{46.67} & 24.36
& 22.27 & [-0.01,+3.39] \\
\rowcolor{metabg}
FLEx
& \cmark & Extrapolation
& 18.00 & \textbf{14.00} & \textbf{9.70} & \textbf{25.75}
& \textbf{46.67} & \textbf{26.92}
& \textbf{23.51} & \textbf{[+1.34,+5.02]} \\

\midrule

\multicolumn{11}{l}{\textbf{Ministral 3 8B}} \\
Independent Sampling
& -- & --
& 48.67 & 46.67 & 35.15 & 42.50 & 46.00 & 59.24
& 46.37 & -- \\
Sequential Revision
& -- & --
& 34.00 & 36.67 & 26.67 & 27.75 & 45.00 & 54.03
& 37.35 & [-11.33,-6.70] \\
Interpolation
& \cmark & Interpolation
& 47.33 & 53.33 & 30.30 & 36.75 & 46.00 & 57.82
& 45.26 & [-3.33,+1.10] \\
Contrastive Decoding
& \xmark & Subtraction
& \textbf{52.00} & 47.33 & 32.73 & 42.00 & 45.33 & 60.28
& 46.61 & [-1.77,+2.25] \\
Contrastive Decoding
& \cmark & Subtraction
& 42.00 & 50.00 & 33.33 & 41.25 & 45.33 & 58.58
& 45.08 & [-2.98,+0.40] \\
\rowcolor{metabg}
FLEx
& \cmark & Extrapolation
& 48.67 & \textbf{56.00} & \textbf{35.76} & \textbf{43.75}
& \textbf{46.67} & \textbf{61.61}
& \textbf{48.74} & \textbf{[+0.52,+4.22]} \\

\midrule

\multicolumn{11}{l}{\textbf{Qwen-3 8B}} \\
Independent Sampling
& -- & --
& 34.67 & 42.67 & 34.55 & 42.50 & 42.67 & 54.60
& 41.94 & -- \\
Sequential Revision
& -- & --
& 26.67 & 29.33 & 26.67 & 28.50 & 37.33 & 54.69
& 33.87 & [-10.51,-5.26] \\
Interpolation
& \cmark & Interpolation
& 36.00 & 32.00 & 30.91 & 36.25 & 38.00 & 53.36
& 37.75 & [-6.31,-1.90] \\
Contrastive Decoding
& \xmark & Subtraction
& 38.00 & 39.33 & \textbf{36.97} & 42.50 & 43.00 & 50.81
& 41.77 & [-2.52,+2.34] \\
Contrastive Decoding
& \cmark & Subtraction
& 41.33 & \textbf{48.00} & 32.12 & 40.75 & 45.67 & 55.92
& 43.97 & [-0.25,+4.46] \\
\rowcolor{metabg}
FLEx
& \cmark & Extrapolation
& \textbf{42.67} & 41.33 & 33.94 & \textbf{44.25}
& \textbf{48.00} & \textbf{56.78}
& \textbf{44.50} & \textbf{[+0.52,+4.74]} \\

\midrule

\multicolumn{11}{l}{\textbf{Qwen-3 14B}} \\
Independent Sampling
& -- & --
& 47.33 & 48.00 & 35.76 & 44.25 & 45.00 & 58.48
& 46.47 & -- \\
Sequential Revision
& -- & --
& 32.67 & 36.67 & 25.45 & 35.50 & 40.67 & 60.19
& 38.52 & [-10.77,-4.76] \\
Interpolation
& \cmark & Interpolation
& 38.00 & 42.67 & 35.15 & 39.25 & 41.33 & 56.68
& 42.18 & [-6.48,-2.07] \\
Contrastive Decoding
& \xmark & Subtraction
& 47.33 & 51.33 & 36.97 & 43.75 & 47.33 & 55.92
& 47.10 & [-1.12,+2.43] \\
Contrastive Decoding
& \cmark & Subtraction
& 50.67 & 52.00 & \textbf{37.58} & \textbf{46.25} & 47.67 & \textbf{64.27}
& 49.74 & \textbf{[+0.93,+5.64]} \\
\rowcolor{metabg}
FLEx
& \cmark & Extrapolation
& \textbf{52.67} & \textbf{58.67} & 35.76 & 46.00
& \textbf{50.67} & 62.75
& \textbf{51.09} & \textbf{[+2.33,+6.92]} \\

\midrule

\multicolumn{11}{l}{\textbf{Qwen-3 32B}} \\
Independent Sampling
& -- & --
& 41.33 & 49.33 & 36.36 & 47.50 & 50.67 & 62.75
& 47.99 & -- \\
Sequential Revision
& -- & --
& 34.67 & 32.67 & 30.91 & 36.00 & 47.00 & 64.55
& 40.97 & [-9.75,-4.67] \\
Interpolation
& \cmark & Interpolation
& 39.33 & 47.33 & 32.73 & 42.00 & 47.33 & 63.51
& 45.37 & [-4.22,-1.02] \\
Contrastive Decoding
& \xmark & Subtraction
& 40.00 & 49.33 & 33.33 & 42.50 & 47.67 & 57.91
& 45.12 & [-4.97,-0.76] \\
Contrastive Decoding
& \cmark & Subtraction
& 48.00 & 51.33 & 36.97 & 45.25 & 52.33 & 62.94
& 49.47 & [-0.98,+3.94] \\
\rowcolor{metabg}
FLEx
& \cmark & Extrapolation
& \textbf{51.33} & \textbf{54.00} & \textbf{38.18} & \textbf{48.00}
& \textbf{53.33} & \textbf{64.74}
& \textbf{51.60} & \textbf{[+1.26,+5.95]} \\

\midrule

\multicolumn{11}{l}{\textbf{Qwen-3 30B-A3B (MoE)}} \\
Independent Sampling
& -- & --
& 46.67 & 50.00 & 31.52 & 44.75 & 47.67 & 57.73
& 46.39 & -- \\
Sequential Revision
& -- & --
& 29.33 & 34.67 & 25.45 & 29.50 & 39.83 & 59.91
& 36.45 & [-12.79,-7.45] \\
Interpolation
& \cmark & Interpolation
& 40.00 & 44.00 & 27.88 & 39.00 & 40.00 & 54.79
& 40.95 & [-7.69,-3.66] \\
Contrastive Decoding
& \xmark & Subtraction
& 46.67 & 57.33 & 35.15 & \textbf{47.50} & 45.33 & 53.93
& 47.65 & [-1.00,+3.57] \\
Contrastive Decoding
& \cmark & Subtraction
& 48.00 & \textbf{59.33} & 32.12 & 45.75 & 51.00 & \textbf{63.51}
& 49.95 & \textbf{[+1.36,+5.64]} \\
\rowcolor{metabg}
FLEx
& \cmark & Extrapolation
& \textbf{48.67} & 54.67 & \textbf{36.97} & 45.50
& \textbf{55.00} & 62.09
& \textbf{50.48} & \textbf{[+1.93,+6.13]} \\

\midrule

\multicolumn{11}{l}{\textbf{Qwen-3 235B-A22B (MoE)}} \\
Independent Sampling
& -- & --
& 46.67 & 62.00 & 35.15 & 51.00 & 52.33 & 68.63
& 52.63 & -- \\
Sequential Revision
& -- & --
& 40.00 & 44.00 & 29.70 & 43.25 & 48.67 & 70.90
& 46.09 & [-9.39,-4.24] \\
Interpolation
& \cmark & Interpolation
& 45.33 & 56.67 & 35.15 & 45.25 & 52.33 & 69.76
& 50.75 & [-4.30,+0.07] \\
Contrastive Decoding
& \xmark & Subtraction
& \textbf{54.67} & 60.00 & 38.18 & \textbf{52.25} & 52.33 & 65.40
& 53.81 & [-1.17,+3.05] \\
Contrastive Decoding
& \cmark & Subtraction
& 44.67 & 58.67 & 37.58 & 50.25 & 53.67 & 69.67
& 52.42 & [-2.60,+1.70] \\
\rowcolor{metabg}
FLEx
& \cmark & Extrapolation
& 53.33 & \textbf{62.67} & \textbf{41.82} & 51.50
& \textbf{56.33} & \textbf{71.85}
& \textbf{56.25} & \textbf{[+1.06,+5.71]} \\

\bottomrule
\end{tabular}%
}
\end{table*}

We show the performance of FLEx against its 5 baselines across 8 models and 6 tasks in \Cref{tab:main-results}. 
We additionally provide the average metric over the 6 tasks and the confidence interval on the difference between each method and independent sampling.
FLEx achieves the best performance on average compared to the other methods across 7/8 different models and sizes.
More importantly, FLEx is the \textit{only} method whose confidence interval relative to independent sampling excludes zero for every model and size, indicating consistent improvements over independent sampling across all evaluated model configurations.
Averaged equally across the eight model configurations, FLEx improves mean solve@8 from $42.81\%$ to $46.15\%$, a gain of $3.34$ percentage points over independent sampling.

One exception is coding with Qwen3, for which the selected configuration uses
the reverse FLEx orientation: we extrapolate from the failure-conditioned logits
away from the clean-context logits. In \Cref{app:hparams}, we analyze this behavior and show that this is because adding environment/execution feedback makes sequential sampling stronger than independent sampling. This does not happen when we replace execution feedback with just binary correct/incorrect feedback. Through this example, we show that a simple directional generalization of FLEx can still outperform feedback-augmented sequential sampling baselines. 

We additionally show the cumulative \textit{solve@8} curves for independent sampling (pass@k), sequential revision (rev@k), and FLEx, averaged across tasks for each model in \Cref{fig:main_result}. 
Across models, FLEx consistently improves over both baselines throughout the sampling trajectory. 
The gains are sustained as $k$ increases.
The FLEx curves remain separated from the baselines rather than crossing them or converging back toward them at larger sampling budgets. 
This suggests that the benefit of FLEx is persistent across attempts, rather than being concentrated only in the first few samples or diminishing as more samples are generated.
We further demonstrate this point in \Cref{subsec:large_k}.

To better understand where these gains come from, we examine the diversity of answers explored by each method in \Cref{fig:novelty}.
Because answer novelty mechanically decreases with the number of attempts, we first match the attempt budget per problem across methods.
We measure answer diversity as the fraction of attempts that produce an answer not previously seen in the same stream, pooling the four math evaluations (i.e., AIME2025, AIME2026, HMMT2026 and IMO-AnswerBench) across the same eight models used in our main experiments.
For each stream of attempts, we evaluate both revision methods on their first $n=\min(k_{\mathrm{FLEx}},k_{\mathrm{rev}})$ attempts and compare against the corresponding expected pass@$n$ diversity under independent sampling.
Under this matched comparison, FLEx produces previously unseen answers at a higher rate than independent sampling by 5.9 percentage points on average, with a positive 95\% confidence interval for all 8 models, while sequential revision produces substantially fewer distinct answers.
This effect is not explained by differences in solving behavior.
Restricting to the subset of problems for which all three methods exhaust all eight attempts without ever finding a correct solution increases the FLEx advantage to 7.3 points, again with positive confidence intervals for all 8 models.
Thus, even when all methods are equally unsuccessful and are compared after the same number of attempts, FLEx explores a broader set of candidate answers, consistent with its use of previous failures as a signal for where not to search again.

We provide qualitative examples by domain and their analysis in \Cref{app:qualitative}.

\begin{figure*}[t]
    \centering

\begin{minipage}[t]{0.49\textwidth}
    \centering
    \includegraphics[width=\linewidth]{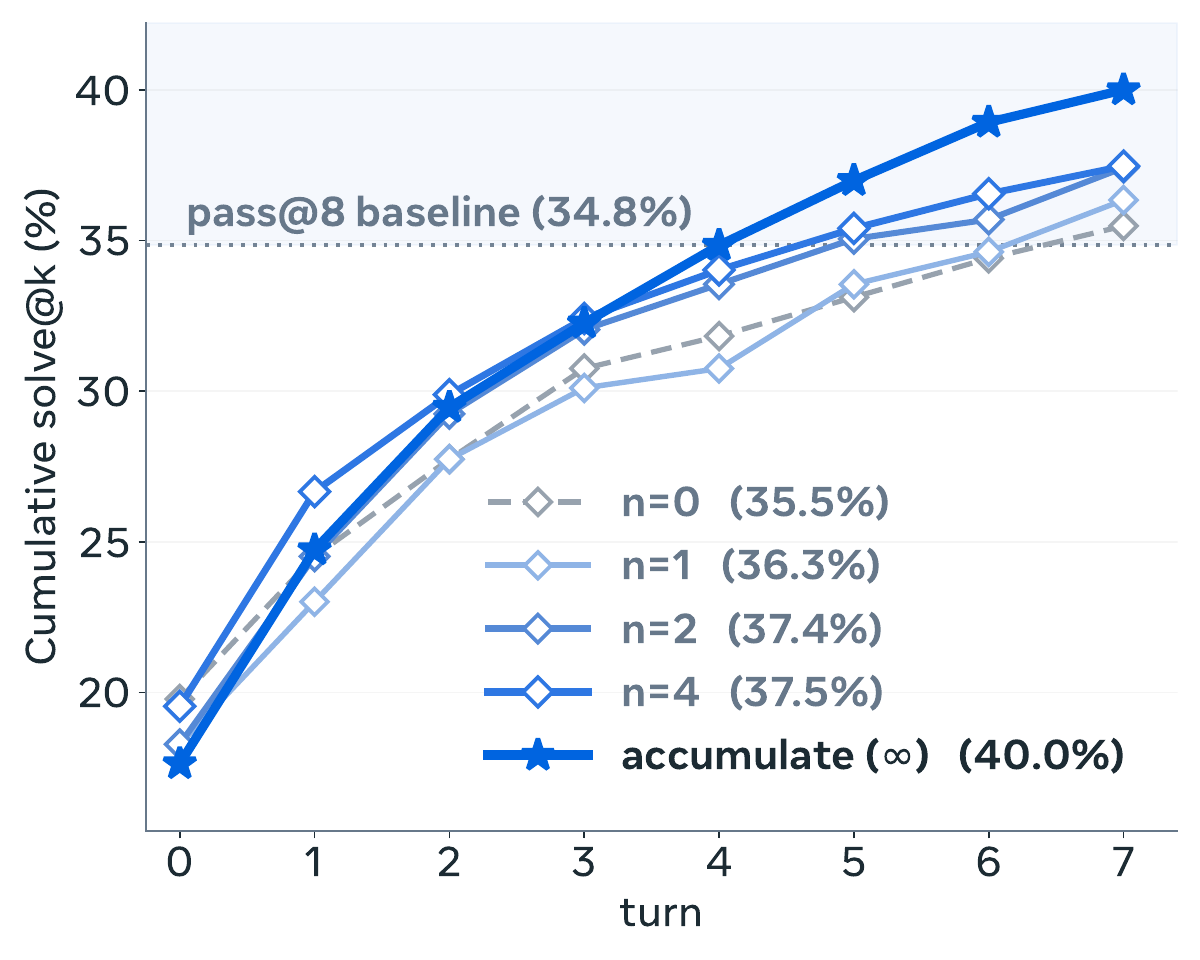}
    \captionof{figure}{\textbf{Scaling the number of model's failures. }
    FLEx keeps improving performance as more prior failures are retained in the failure-conditioned context.}
    \label{fig:k-cumulative-solve}
\end{minipage}
\hfill
\begin{minipage}[t]{0.49\textwidth}
    \centering
    \includegraphics[width=\linewidth]{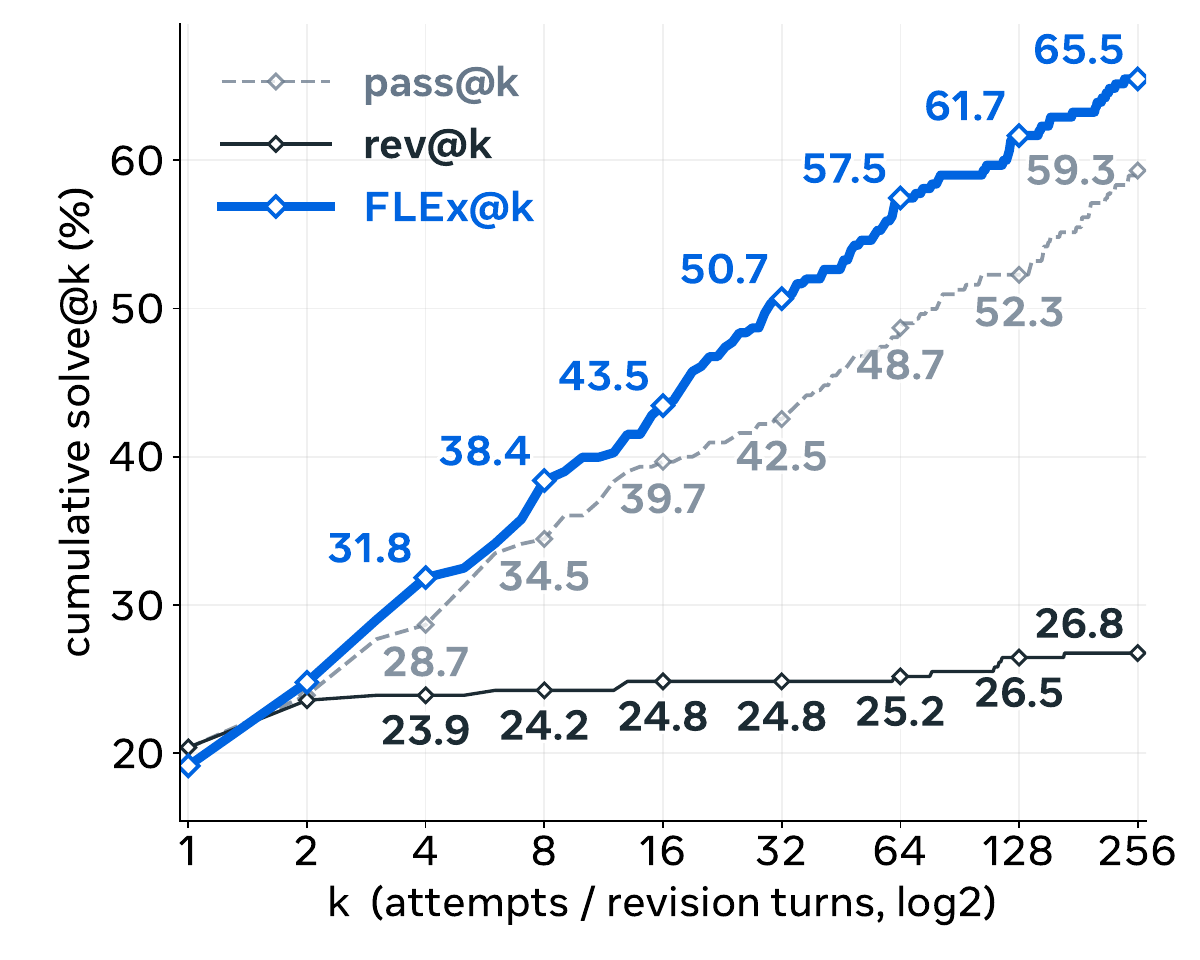}
\captionof{figure}{\textbf{Scaling the number of attempts to 256. }
FLEx maintains a higher cumulative solve rate than independent sampling and sequential revision as the number of attempts increases.}
    \label{fig:flex-k256-pooled}
\end{minipage}
\end{figure*}

\subsection{Scaling the number of failures to contrast}
\label{sec:num_failures}
We next evaluate whether the gains of FLEx scale as we increase the number of failures in the failure-conditioned context for contrast.
To experiment with this, we evaluate Qwen3-4B over AIME 2025, AIME 2026, and HMMT 2026 on Avg@5, and only keep $n$ number (i.e., 0, 1, 2, 4) of failed attempts for up to $k$ turns that result in solve@k.
When $k > n$, we randomly compose $n$ attempts to serve as the failure-conditioned context, and present evaluation results in \Cref{fig:k-cumulative-solve}.
As shown, solve@8 increases monotonically with the amount of accumulated failure, where not accumulating failure at all (i.e., $n = 0$) reduces the performance close to the pass@8 baseline.
This result highlights a key distinction between directly conditioning on failed reasoning and using it contrastively.
Additional failed context may trap sequential revision in previously explored behaviors, whereas FLEx can extract an increasingly informative signal for where not to explore.
Consequently, these failures become more useful as they accumulate when used through contrastive guidance.

\subsection{Scaling the number of attempts}
\label{subsec:large_k}
Beyond scaling the number of failures in a failure-conditioned context, we study whether the gain from FLEx persists if we scale solve@k at a much larger $k$.
We evaluate Qwen3-4B on AIME 2025 and HMMT 2026 on Avg@5, and evaluate the model's solve@k for $k=256$.
To handle the unbounded growing context issue with methods based on sequential revision (i.e., rev@k and FLEx@k), we randomly compose a subset of 7 turns (i.e., failed attempts) as history for $k \geq 8$.
Then, we compare the performance among pass@k, rev@k and FLEx@k as they scale to $k=256$.
We show the scaling curve in \Cref{fig:flex-k256-pooled}.
As shown, from $k = 2$ onward, FLEx@k is strictly above pass@k, and the advantage widens through the mid-range.
The largest gap of 9.4pp occurs at $k=125$ and narrows slightly at the far end as pass@k catches up on the easy problems.
FLEx reaches the coverage obtained by independent sampling at 256 attempts after approximately 104 attempts, demonstrating substantially better sample efficiency under an attempt-count budget. 

\section{FLEx in post-training}
\label{sec:rjs}

\begin{table*}[t]
\centering
\caption{\textbf{Downstream performance (\%) after rejection sampling and supervised
fine-tuning on Qwen3-4B.} S/P denotes number of solved samples collected per prompt, where ``One'' retains one randomly selected correct trajectory and All retains every correct trajectory.
Token-matched (i.e., ``Token'') models are evaluated at equal training-token budgets while Epoch-matched (i.e., ``Epoch'') models are evaluated at the end of 1 epoch.
All evaluations use independent sampling. Bold indicates the higher
accuracy within each matched Pass@8 versus FLEx@8 pair.}
\label{tab:rjs}
\setlength{\tabcolsep}{2.5pt}
\resizebox{\textwidth}{!}{
\begin{tabular}{lllr*{10}{r}}
\toprule
\multirow{2}{*}{S/P}
& \multirow{2}{*}{Collector}
& \multirow{2}{*}{Budget}
& \multirow{2}{*}{Steps}
& \multicolumn{2}{c}{OpenR1}
& \multicolumn{2}{c}{AIME25}
& \multicolumn{2}{c}{AIME26}
& \multicolumn{2}{c}{HMMT26}
& \multicolumn{2}{c}{IMO-AnswerBench} \\
\cmidrule(lr){5-6}
\cmidrule(lr){7-8}
\cmidrule(lr){9-10}
\cmidrule(lr){11-12}
\cmidrule(lr){13-14}
& & & &
pass@1 & pass@8 &
pass@1 & pass@8 &
pass@1 & pass@8 &
pass@1 & pass@8 &
pass@1 & pass@8 \\
\midrule

-- & Base & -- & --
& 54.04 & 80.00
& 21.08 & 40.67
& 16.75 & 42.00
& 17.95 & 29.70
& 15.47 & 35.00 \\

\midrule

One & Pass@8 & Token & 40
& 56.71 & 80.67
& 24.75 & 38.67
& 16.50 & 40.67
& 19.32 & 30.30
& 17.78 & 39.00 \\

One & FLEx@8 & Token & 40
& \textbf{58.08} & \textbf{82.33}
& \textbf{25.17} & \textbf{46.00}
& \textbf{20.08} & \textbf{46.67}
& \textbf{21.52} & \textbf{33.94}
& \textbf{20.22} & \textbf{43.50} \\

\midrule

One & Pass@8 & Epoch & 89
& 56.46 & 81.00
& 23.25 & 36.67
& 16.83 & 39.33
& 19.32 & 30.91
& 17.00 & 35.50 \\

One & FLEx@8 & Epoch & 123
& \textbf{60.46} & \textbf{84.00}
& \textbf{24.50} & \textbf{46.00}
& \textbf{22.17} & \textbf{45.33}
& \textbf{21.14} & \textbf{31.52}
& \textbf{20.38} & \textbf{44.75} \\

\midrule

All & Pass@8 & Token & 40
& 55.88 & \textbf{82.33}
& 22.17 & 38.67
& 17.67 & 42.00
& 17.58 & 27.27
& 17.66 & 39.25 \\

All & FLEx@8 & Token & 40
& \textbf{58.25} & 82.00
& \textbf{25.58} & \textbf{48.00}
& \textbf{23.92} & \textbf{56.67}
& \textbf{20.23} & \textbf{32.73}
& \textbf{21.53} & \textbf{44.75} \\

\midrule

All & Pass@8 & Epoch & 429
& 57.21 & 82.33
& 22.08 & 36.67
& 16.92 & 41.33
& 17.35 & 29.09
& 19.03 & 40.00 \\

All & FLEx@8 & Epoch & 515
& \textbf{58.79} & \textbf{84.00}
& \textbf{22.75} & \textbf{44.67}
& \textbf{21.50} & \textbf{50.00}
& \textbf{20.23} & \textbf{34.55}
& \textbf{20.62} & \textbf{44.25} \\

\bottomrule
\end{tabular}
}
\end{table*}
We next investigate whether FLEx's improved solution discovery translates into higher-quality training data for supervised finetuning via rejection sampling. We construct a training corpus of 20,000 mathematical problems from OpenR1-Math-220k \citep{openr1}.
Using Qwen3-4B, we collect 8 trajectories per problem through either independent sampling (pass@8) or FLEx (FLEx@8), retaining all 8 attempts without early stopping. 
We construct two datasets for each collection method: \emph{one-per-problem}, containing one random correct trajectory per problem, and \emph{all-samples}, containing all correct trajectories. 
We evaluate both at matched training-token budgets (i.e., 40 steps with 262,144 tokens per step) and after one epoch on a held-out OpenR1 subset and four out-of-distribution mathematical reasoning benchmarks: AIME 2025, AIME 2026, HMMT 2026, and IMO-AnswerBench \citep{luong-etal-2025-towards} (more setup details in \Cref{app:rjs_setup}).

As shown in \Cref{tab:rjs}, FLEx-collected trajectories generally outperform independently sampled trajectories under matched training-token budgets, with gains across all evaluated benchmarks except OpenR1 pass@8 in the all-samples setting.
The all-samples FLEx model improves average out-of-distribution (AIME25, AIME26, HMMT26, IMO-AnswerBench) pass@1 and pass@8 over the base model by +5.26 and +8.90 percentage points, respectively.
In contrast, independently sampled training data yield no statistically significant improvement in pass@8.

Retaining all correct trajectories further improves FLEx-trained models, whereas independently sampled models benefit little from additional trajectories.
The advantage persists when retaining only one correct trajectory per solved prompt, approximately controlling for dataset size.
Moreover, FLEx achieves its strongest results at matched training-token budgets rather than after a full epoch, showing that the gains cannot be attributed simply to training on more tokens.
Notably, in the one-epoch comparison, models trained on FLEx-collected data achieve better performance than those trained on independently sampled data despite requiring fewer than $0.5\times$ as many supervised-finetuning steps in the one-sample-per-prompt setting.

\section{Related Works}
\label{sec:rw}

\textbf{Test-Time Scaling in Large Language Models.}
Test-time scaling (TTS) improves the reasoning and task accuracy of large language models (LLMs) by allocating additional inference compute to generating, evaluating, and refining candidate solutions~\citep{wei2022chain, wang2022self, snell2024scaling, muennighoff2025s1}. 
Existing TTS methods broadly fall into two regimes: parallel and sequential.
\textit{Parallel methods}~\citep{cobbe2021training, wang2022self, chen2023universal, ning2024skeleton, wu2025mode} independently sample multiple reasoning traces without sharing context and aggregate their resulting answers.
Although these methods achieve promising performance gains, their sampling efficiency is limited because different samples often concentrate on a small number of reasoning patterns.
\textit{Sequential approaches}~\citep{madaan2023self, liktpo} condition on the model's previous solutions and corresponding feedback to improve subsequent reasoning.
These methods demonstrate that iterative refinement can improve generation quality, particularly when reliable external feedback or tools are available~\citep{madaan2023self, shinn2023reflexion, gou2024critic}, although recent work has shown that iterative refinement often underperforms parallel methods under the same number of attempts \citep{liu2026agents, cheng2026contextual, gu2026understanding}.
FLEx tackles TTS in a sequential way by treating sequential sampling as the branch to be contrasted.

\textbf{Adaptive and Structured Reasoning Methods.}
Beyond fixed parallel or sequential strategies, adaptive and structured reasoning methods dynamically organize inference-time computation according to the structure and difficulty of each problem.
Tree of Thoughts~\citep{yao2023tree}, Graph of Thoughts~\citep{besta2024graph}, and Language Agent Tree Search~\cite{zhou2023language} explore intermediate reasoning states through structured search.
Other approaches adapt the amount of inference-time computation by terminating sampling based on answer consistency, selecting search strategies with problem difficulty, and adjusting reasoning depth using verifier rewards~\citep{aggarwal2023let, snell2024scaling, zhao2025t2}.
Recent methods further exploit parallelizable structures in reasoning traces by allowing models to determine when to branch into parallel threads and when to merge their results~\citep{pan2025learning, yang2026multiverse, jin2025learning, zheng2026parallel, lian2025threadweaver}.
These methods extend from the two primitives of sampling, i.e., parallel and sequential, by introducing higher-level structures for organizing inference-time computation. In this work, we focus on the underlying sequential sampling primitive itself, leaving its integration with more structured or adaptive inference procedures to future work.

\textbf{Contrastive and Guided Decoding.}
Contrastive and guided decoding methods steer generation at inference time by combining predictive distributions associated with different behaviors or conditions. Existing methods primarily differ in how they construct this contrast. Model-based approaches combine expert and anti-expert models or contrast stronger and weaker language models~\citep{liu-etal-2021-dexperts,li2023contrastive, o2023contrastive}, while layer-based methods contrast predictions from different model layers~\citep{chuang2024dola}. Condition-based approaches instead contrast the same model under conditional and unconditional context \citep{ho2022classifier, sanchez2023staytopicclassifierfreeguidance}, with and without external evidence \citep{zhao-etal-2024-enhancing,shi-etal-2024-trusting}, or under positive and negative prompts \citep{zhong-etal-2024-rose,peng-etal-2025-enhancing,bi2026promptcdtesttimebehaviorenhancement}. These methods construct the contrast \emph{a priori}, independently of the model's search trajectory.
FLEx instead constructs its contrast \emph{from the search itself}: each verified failure and its feedback define a new contrastive condition, whose induced predictive shift is used to steer the next attempt.
\section{Conclusion}
We introduced Failure Logit Extrapolation (FLEx), a training-free decoding method that uses the contrast between clean-context and failure-conditioned predictions to guide subsequent attempts.
Across models, scales, and reasoning domains, FLEx improves solution discovery while maintaining greater exploration than independent sampling and sequential revision.
Our results show that failed attempts can provide a useful test-time search signal when used contrastively, and that richer feedback can further change how this signal should be exploited.
Finally, FLEx-collected trajectories improve downstream rejection-sampling training, suggesting that better test-time exploration can also translate into better post-training data.
We believe that some interesting extensions to this work include checking if FLEx can be used for rollout generation in reinforcement learning, benchmarking FLEx on more model families, including frontier models, and exploring more efficient methods to contrastively utilize failed predictions to improve final prediction.

\clearpage
\newpage
\bibliographystyle{assets/plainnat}
\bibliography{paper}

\clearpage
\newpage
\newpage
\appendix

\section{Prompts, Hyperparameters and Setup for Experiments}
\label{app:setup}

\subsection{Models}
\label{app:models}

All models are instruction-tuned checkpoints evaluated in their default instruct mode, served with vLLM in \texttt{bfloat16}. Table~\ref{tab:app-models} lists the eight models and the tensor
parallelism used for each. The same weights serve both the clean and the
failure-conditioned context: FLEx never loads a second model, so its memory
footprint of the weight is identical to that of the baselines.

\begin{table}[ht]
\centering
\small
\begin{tabular}{llrr}
\toprule
Model & Family & Params (active) & TP \\
\midrule
Qwen3 4B          & Qwen3       & 4B          & 1 \\
Qwen3 8B          & Qwen3       & 8B          & 1 \\
Qwen3 14B         & Qwen3       & 14B         & 2 \\
Qwen3 32B         & Qwen3       & 32B         & 4 \\
Qwen3 30B-A3B     & Qwen3 (MoE) & 30B (3B)    & 4 \\
Qwen3 235B-A22B   & Qwen3 (MoE) & 235B (22B)  & 8 \\
Granite 3.3 8B    & Granite 3.3 & 8B          & 1 \\
Ministral 3 8B    & Ministral 3 & 8B          & 1 \\
\bottomrule
\end{tabular}
\caption{\textbf{Models evaluated.} Parenthesised counts are active parameters per
token for the mixture-of-experts models.}
\label{tab:app-models}
\end{table}

\subsection{Benchmarks, verifiers and feedback}
\label{app:tasks}

We use six benchmarks in three domains, chosen because each admits a fully
automatic and objective verifier and the three domains are commonly used for reasoning evaluations \citep{yang2025qwen3, huang2026step, team2025gemma}. 
\Cref{tab:app-tasks} summarizes them.

\begin{table}[ht]
\centering
\small
\begin{tabular}{llrll}
\toprule
Benchmark & Domain & Problems & Seeds & Verifier / feedback signal \\
\midrule
AIME 2025          & Math & 30   & 5 & symbolic answer equivalence; correctness only \\
AIME 2026          & Math & 30   & 5 & symbolic answer equivalence; correctness only \\
HMMT Feb 2026      & Math & 33   & 5 & symbolic answer equivalence; correctness only \\
IMO-AnswerBench    & Math & 400  & 1 & symbolic answer equivalence; correctness only \\
IFBench            & IF   & 300  & 1 & per-constraint checkers; list of violated constraints \\
LiveCodeBench v6   & Code & 1055 & 1 & test-case execution; failing input/output or error \\
\bottomrule
\end{tabular}
\caption{\textbf{Benchmarks}. 
``Seeds'' is the number of independent sampling seeds averaged over; 
the three competition-math sets are reported as the mean over five seeds (reported as avg@5 in the main text), the remaining three as a single seed.}
\label{tab:app-tasks}
\end{table}

\paragraph{Answer equivalence on math.} Math answers are graded with HuggingFace's \texttt{math-verify} (v0.9.0), parsing both sides with its \LaTeX{} and plain-expression extractors and comparing with its symbolic \texttt{verify}. 
A prediction is therefore scored correct if it is \emph{symbolically} equivalent to the reference.
Grading runs in a worker pool with a per-call timeout, since a small number of adversarial expressions can make symbolic comparison hang.

Both the reference and the prediction are wrapped in \verb|$...$| identically before parsing, as \texttt{math-verify}'s \LaTeX{} extractor
only fires on delimited input, so passing a bare prediction against a delimited reference silently extracts nothing and returns \emph{false} for a character-identical answer --- e.g.\ reference \verb|$\frac{1}{2}$| against prediction \verb|\dfrac{1}{2}|. 
The issue is confined to non-integer references, of which IMO-AnswerBench has $173/400$ and HMMT Feb 2026 $17/33$; AIME answers are integers in $[0,999]$ and parse identically either way, so those two columns are provably unaffected. All reported math numbers use the symmetric wrapping.

\paragraph{Verifiers on the other two domains.} 
Instruction following uses IFBench's own per-constraint checkers, which return the set of violated constraint identifiers. 
Coding uses LiveCodeBench's execution harness, which runs the extracted program against the problem's test cases in a sandboxed subprocess and returns the first failing case or the interpreter error. 

\paragraph{Feedback content.} 
The feedback appended after a failed attempt is the weakest signal the domain naturally provides, and it differs by domain because the domains differ in what a verifier can cheaply report:

\begin{itemize}
\item \textbf{Math}: correctness only, naming the rejected answer.
\begin{quote}\ttfamily\small
Your previous answer of '\{answer\}' is incorrect. Please try again, reasoning step by step, and put your final answer in \textbackslash boxed\{\}.
\end{quote}
\item \textbf{Instruction following}: the identifiers of the constraints that were violated.
\begin{quote}\ttfamily\small
Your response did not follow the following constraint(s): \{ids\}. Please revise the response to satisfy all constraints and try again.
\end{quote}
\item \textbf{Coding}: the execution outcome. 
For a wrong answer, the failing input, the produced output and the expected output;
for a compilation error or timeout, the interpreter message. 
Long fields are truncated to 400 characters so the failure-conditioned context stays bounded:
\begin{quote}\ttfamily\small
The above code is incorrect and got a wrong answer.\\
Input: \{inputs\}\\
Generated Output: \{output\}\\
Expected: \{expected\}
\end{quote}
\end{itemize}

Note that the math feedback is strictly less informative than the other two.
It says only \emph{that} the attempt failed. 
That FLEx still improves over independent sampling on math indicates the gain does not depend on the feedback carrying diagnostic content.
The contrast is driven by conditioning on the failed trajectory itself, not by the model reading a useful critique.

\subsection{Prompts}
\label{app:prompts}

Every method in the paper uses the same system prompt, \texttt{"You are a helpful assistant."}, and the same first user turn: the problem statement followed by a short answer-format instruction. 
The format instruction is the only part that varies by domain, and it is held fixed across all methods so that the clean and failure-conditioned contexts differ only in the presence of prior attempts.

\begin{itemize}
\item \textbf{Math} (all four benchmarks):
\texttt{" Please reason step by step, and put your final answer within
\textbackslash boxed\{\}."}
\item \textbf{Coding}: \texttt{" Put your final complete solution in the last
```python fenced block of your response, and any other code snippets in plain
``` fenced blocks."}
\item \textbf{Instruction following}: no suffix. IFBench prompts already carry
their own constraints, and appending a format instruction would introduce an
instruction the benchmark does not score.
\end{itemize}

The clean context $H_c$ is exactly this two-message prompt and is never
extended. The failure-conditioned context $H_f$ starts identical and grows by two
messages per failure: the assistant's failed attempt, then a user turn holding
the feedback above.

\subsection{Decoding and generation budget}
\label{app:decoding}

Sampling is identical for every method and every model: temperature $0.7$,
top-$p$ $1.0$, and top-$k$ disabled.
Generation length and context window vary by domain, because the failure-conditioned context grows with each attempt and must still fit after eight turns (\Cref{tab:app-decoding}). 
Qwen3 models use YaRN RoPE scaling to reach the required context length; Granite 3.3 and Ministral 3 have sufficient native context and use none.

\begin{table}[ht]
\centering
\small
\begin{tabular}{lrrl}
\toprule
Domain & Max new tokens & Context window & RoPE scaling\\
 &    &   & (Qwen3 only) \\
\midrule
Math (all four)        & 16{,}384 & 163{,}840 & $4\times$ \\
Instruction following  & 4{,}096  & 32{,}768  & $2\times$ \\
Coding                 & 8{,}192  & 81{,}920  & $2\times$ \\
\bottomrule
\end{tabular}
\caption{Generation budget per domain, shared by all methods. The context
window is sized to accommodate the observed eight-attempt histories without truncation.}
\label{tab:app-decoding}
\end{table}

A single decoding implementation serves all methods. 
The baselines that do not require a contrast are run through the same code path with the contrast disabled rather than through a separate sampler.
We implement the algorithm within the vLLM framework \citep{kwon2023efficient}, and all experiments are done within it.
We commit to releasing the implementation.

\subsection{FLEx Hyperparameters}
\label{app:hparams}

FLEx has two continuous hyperparameters: the guidance strength $\lambda$
\citep{o2023contrastive} and the plausibility threshold $\alpha$
\citep{li2023contrastive}, which retains only tokens whose clean-context logit
is within $\log \alpha$ of the clean-context maximum.
\Cref{tab:flex-hparams} reports the settings used for every reported result.

\begin{table}[ht]
\centering
\small
\begin{tabular}{llll}
\toprule
Family & Math (4 evals) & Inst.\ following & Coding \\
\midrule
Qwen3 (all six sizes)
    & $\lambda=0.8,\ \alpha=10^{-3}$
    & $\lambda=0.8,\ \alpha=10^{-5}$
    & $\lambda=0.2,\ \alpha=10^{-6}$\textsuperscript{\dag} \\
Granite 3.3 8B
    & $\lambda=0.2,\ \alpha=10^{-4}$
    & $\lambda=0.8,\ \alpha=10^{-5}$
    & $\lambda=0.1,\ \alpha=10^{-4}$ \\
Ministral 3 8B
    & $\lambda=0.2,\ \alpha=10^{-8}$
    & $\lambda=0.2,\ \alpha=10^{-2}$
    & $\lambda=0.2,\ \alpha=10^{-4}$ \\
\bottomrule
\end{tabular}
\caption{\textbf{FLEx hyperparameters.}
A single setting is shared by all six Qwen3 sizes within each domain; no per-size tuning is performed.
\textsuperscript{\dag}Qwen3 coding uses the reverse orientation described below.}
\label{tab:flex-hparams}
\end{table}

\paragraph{Selection protocol.}
\label{app:hp-selection}
$\lambda$ and $\alpha$ are selected from a small grid
($\lambda \in \{0.1,0.2,0.4,0.6,0.8\}$,
$\alpha \in \{10^{-2},\dots,10^{-8}\}$) for each model family and domain.
We jointly select $\lambda$, $\alpha$, and the extrapolation orientation on a held-out validation set using solve@8 as the selection metric.
The selected configuration is then frozen before evaluation on the reported test benchmarks.
For Qwen3, a single configuration is shared across all six model sizes within each domain, so the scale sweep in \Cref{fig:main_result} involves no per-size tuning.

\paragraph{Coding uses a swapped contrast for Qwen3.}
For Qwen3 coding, the selected configuration uses the reverse FLEx orientation.
The failure-conditioned logits become the base and the clean-context logits become the subtracted term,
$z = (1{+}\lambda)z_f - \lambda z_c$, while the plausibility mask remains gated on $z_c$.
This corresponds to extrapolating away from the failure-history-free clean-context prediction rather than away from the failure-conditioned prediction.

This behavior coincides with a qualitative difference between Qwen3 coding and the settings in which the default orientation is selected.
On LiveCodeBench, sequential revision outperforms independent sampling across the Qwen3 scale ladder
(e.g.\ $54.69$ vs.\ $54.60$ at 8B and $70.90$ vs.\ $68.63$ at 235B-A22B),
indicating that the execution feedback makes conditioning on the failure history useful for this model family.
In contrast, Granite 3.3 and Ministral 3 retain the default orientation on coding; for these models, sequential revision remains weaker than independent sampling
($17.35$ vs.\ $26.07$ and $54.03$ vs.\ $59.24$, respectively).

\paragraph{The coding exception is associated with feedback richness rather than the domain itself.}
We test this interpretation by reducing the coding verifier feedback to the same type of binary correctness signal used in the mathematics evaluations.
Specifically, we replace the full execution report
(failing input, produced output, and expected output)
with the message
\texttt{"The above Python code is incorrect. Please try again."},
while leaving the remaining evaluation procedure unchanged.
\Cref{tab:app-fb} reports the resulting sequential-revision performance across the Qwen3 scale ladder.

\begin{table}[ht]
\centering
\small
\begin{tabular}{lrrrrr}
\toprule
& & \multicolumn{2}{c}{rev@8} & \multicolumn{2}{c}{$\Delta$ vs.\ pass@8} \\
\cmidrule(lr){3-4}\cmidrule(lr){5-6}
Model & pass@8 & execution fb.\ & binary fb.\ & execution & binary \\
\midrule
Qwen3 4B        & 48.53 & 49.67 & 42.75 & $+1.14$ & $-5.78$ \\
Qwen3 8B        & 54.60 & 54.69 & 52.99 & $+0.09$ & $-1.61$ \\
Qwen3 14B       & 58.48 & 60.19 & 53.36 & $+1.71$ & $-5.12$ \\
Qwen3 32B       & 62.75 & 64.55 & 55.17 & $+1.80$ & $-7.58$ \\
Qwen3 30B-A3B   & 57.73 & 59.91 & 58.58 & $+2.18$ & $+0.85$ \\
Qwen3 235B-A22B & 68.63 & 70.90 & 62.94 & $+2.27$ & $-5.69$ \\
\midrule
\multicolumn{4}{l}{\emph{models where revision beats independent sampling}}
& 6/6 & 1/6 \\
\bottomrule
\end{tabular}
\caption{\textbf{Sequential revision on LiveCodeBench v6 ($n{=}1055$) under the full execution report versus a single correctness bit.}
Independent sampling is unaffected by the feedback change because it never observes feedback, so the pass@8 column serves as a fixed reference for both conditions.
Everything except the content of the feedback turn is held constant.}
\label{tab:app-fb}
\end{table}

With execution feedback, sequential revision outperforms independent sampling on all six Qwen3 sizes.
With binary correctness feedback, it does so on only one of the six, losing between $1.6$ and $7.6$pp on the other five, with a mean swing of $-5.7$pp.
Coding is therefore not intrinsically a domain in which sequential revision is stronger.
When the feedback is reduced to the binary signal used in the mathematics evaluations, the advantage of conditioning on the failure history largely disappears.

This result supports interpreting the selected orientation as a function of feedback informativeness rather than task type.
In particular, sufficiently informative verifier feedback can make the failure-conditioned prediction a useful base for extrapolation, consistent with the reverse orientation selected for Qwen3 coding.

\subsection{Baselines}
\label{app:baselines}

All five comparison methods use the same prompts, sampling settings, generation
budget, verifier, feedback, random seeds, and attempt budget described above.
They differ only in whether and how the clean-context and failure-conditioned
predictions are used. Together, these baselines isolate two design choices in
FLEx: \emph{what} provides the contrast and \emph{how} that contrast is combined
with the model's prediction.

\begin{itemize}

\item \textbf{Independent sampling (pass@$k$).}
We draw $k$ i.i.d.\ samples from the clean context. No failure history or
feedback is provided, and no contrastive signal is used.

\item \textbf{Sequential revision (rev@$k$).}
We sample directly from the failure-conditioned context, which accumulates every
previous failed attempt and its corresponding feedback. No contrast is applied.
This is the standard self-refinement setting.

\item \textbf{Interpolation.}
We combine the two predictions as
$z = \tfrac{1}{2}z_c + \tfrac{1}{2}z_f$.
This uses the same two-stream construction as FLEx but forms a convex
combination rather than extrapolating beyond either prediction. It therefore
tests whether the benefit comes simply from mixing the clean and
failure-conditioned views, rather than from extrapolation.

\item \textbf{Contrastive decoding, fixed negative prompt.}
We use $z = z_c - z_f$, where $z_f$ is produced from a second copy of the clean
prompt with a fixed negative instruction appended to the user turn:
\begin{quote}
\ttfamily\small
You are a careless student. Use quick, intuitive reasoning, take shortcuts
whenever possible, and do not carefully verify intermediate steps or the final
answer.
\end{quote}
This context is constructed once and never updated: it contains no previous
attempt, no verifier feedback, and no information specific to the model's
failures on the current problem. It therefore ablates the use of
\emph{online, instance-specific failures}. If a generic negative condition were
sufficient to provide the useful contrast, this baseline should perform
similarly to contrastive decoding with online failures.

\item \textbf{Contrastive decoding, online failures.}
We again use $z = z_c - z_f$, but now $z_f$ is obtained from the same
accumulating failure-conditioned context used by FLEx. This keeps the contrast source
fixed while replacing FLEx's extrapolation with direct logit subtraction, and
therefore serves as an ablation of the \emph{extrapolation operator}.

\end{itemize}

\paragraph{Plausibility threshold for subtractive contrastive decoding.}
Both contrastive-decoding baselines use $\alpha = 0.1$ rather than inheriting
the substantially smaller $\alpha$ values used by FLEx. The plausibility mask
plays a different role under pure subtraction. FLEx retains the clean-context
prediction as an explicit base, $z_{\mathrm{FLEx}} = z_c + \lambda(z_c-z_f)$,
while interpolation forms a convex combination of $z_c$ and $z_f$. In contrast,
subtractive decoding uses the pure difference $z_c-z_f$ and therefore has no
base logit vector anchoring the resulting scores to the model's original token
distribution. A token can consequently receive a large contrastive score even
when it is unlikely under both contexts, provided that one context assigns it a
less negative logit than the other.

The plausibility mask is therefore particularly important for subtractive
decoding, where it restricts sampling to tokens that remain sufficiently
plausible under the clean-context distribution. Reusing FLEx's much smaller
$\alpha$ would make this constraint substantially weaker and can cause the
subtractive baseline to fail for reasons unrelated to the comparison between
subtraction and extrapolation. Empirically, at $\alpha = 10^{-4}$ the
subtractive baselines frequently fail to terminate properly. We therefore use
$\alpha = 0.1$, which is also the value used by \citet{li2023contrastive}, from
whom this baseline is adapted.

\subsection{Metric and statistical protocol}
\label{app:metric}

\paragraph{Averaging.} 
For the three competition-math benchmarks we run five seeds and report the mean. 
IMO-AnswerBench, IFBench and LiveCodeBench are run at a single seed; their problem counts (400, 300, 1055) make the per-benchmark standard error comparable to the five-seed average of a 30-problem set.
The ``Avg.'' column is the unweighted mean of the six benchmark values, so each task counts once regardless of size. 
Weighting by problem count would let LiveCodeBench and IMO-AnswerBench supply $79\%$ of a number the table presents as an average over six equally-weighted tasks.

\paragraph{Confidence intervals.} 
The final column of \Cref{tab:main-results} is a $95\%$ interval on the difference from independent sampling, paired \emph{per problem} within each benchmark and then combined across benchmarks with equal task weight: $D = \frac{1}{E}\sum_e d_e$ and $\mathrm{Var}(D) = \frac{1}{E^2}\sum_e \mathrm{Var}(d_e)$, where $d_e$ is the paired mean difference on benchmark $e$. 

\subsection{Rejection sampling and supervised fine-tuning setup}
\label{app:rjs_setup}

\paragraph{Collection.} 20{,}000 problems from OpenR1-Math-220k, Qwen3 4B, eight trajectories per problem, generated either by independent sampling or by FLEx ($\lambda = 0.8$, $\alpha = 10^{-3}$). 
We do not stop FLEx when the correct sample is generated. 
Instead, we let it continue so each method spends exactly eight generations per problem, and any difference in dataset size reflects how many of those generations were correct and the length of these generations.

\paragraph{Datasets.} \textsc{one} keeps one uniformly-chosen correct trajectory per solved problem, approximately controlling for dataset size; 
\textsc{all} keeps every correct trajectory.

\paragraph{Training.} Full-parameter supervised fine-tuning of Qwen3 4B in
\texttt{bfloat16} with a global batch size of 16.
Learning rate is set to $1\times10^{-5}$ with cosine schedule and $3\%$ warmup, weight decay of $0.01$, sequence length of $16{,}384$ with example
packing with DeepSpeed ZeRO-2, using LlamaFactory \citep{zheng2024llamafactory}. 
With packing, every optimizer step consumes exactly
$16 \times 16{,}384 = 262{,}144$ tokens, so step 40 is $10.5$M tokens for both methods.
This is the token-matched checkpoint reported as ``Token''. 
The ``Epoch'' rows are the end of one epoch and are \emph{not} compute-matched: the FLEx corpus needs $123$ steps against independent sampling's $89$ in the \textsc{one} setting, because FLEx solutions are longer.
Both are reported for exactly that reason, and the token-matched pair is the controlled comparison.

\paragraph{Evaluation.} Identical for the base model and every checkpoint: eight independent samples per problem at temperature $0.7$ under the math settings of \Cref{tab:app-decoding}, from which pass@1 (mean per-sample accuracy) and pass@8 (solved by any of the eight) are computed. No checkpoint is evaluated with FLEx, as the question is whether FLEx-collected \emph{data} yields a better model, so the decoding method must not differ at evaluation time.

\subsection{Why baseline levels differ across settings}
\label{app:baseline_settings}

Absolute scores should not be compared across the three experimental settings,
because they use different context configurations. The only differences are the
RoPE scaling configuration and the per-turn token budget.

\begin{center}
\small
\begin{tabular}{llll}
\toprule
Setting & RoPE & \texttt{max\_tokens} & Qwen3 4B pass@8, IMO-AB \\
\midrule
Main experiments (\Cref{tab:main-results}) & YaRN, factor $4$ & $16{,}384$ & $42.0$ \\
History ablation (\Cref{fig:k-cumulative-solve}) & YaRN, factor $2$ & $8{,}192$ & --- \\
Rejection sampling (\Cref{tab:rjs}) & native & $32{,}768$ & $35.0$ \\
\bottomrule
\end{tabular}
\end{center}

We deliberately disable YaRN in the rejection-sampling study because static
YaRN affects the compared models differently when their output-length
distributions differ. In our measurements, enabling YaRN leaves the base model
essentially unchanged ($17.63 \rightarrow 17.69$ pass@1), while improving the
FLEx-trained student from $18.33$ to $20.22$ as its truncation rate falls from
$12.74\%$ to $3.71\%$. Since the FLEx-trained student also tends to generate
longer outputs, retaining YaRN would introduce a configuration-dependent
advantage for the model whose performance is being evaluated.

The resulting shift in absolute performance is systematic rather than sampling
noise. Holding the checkpoint, benchmark, and prompt fixed while varying only
the context configuration, Qwen3 4B obtains $42.0$ versus $35.0$
pass@8 on IMO-AnswerBench, a paired difference of $+7.00$\%
($95\%$ CI $[+3.25,+10.75]$ over the same $400$ problems). On the smaller
$30$--$33$ problem competition benchmarks, the two configurations are
statistically indistinguishable, so this difference is only reliably resolved
on the larger benchmark.

These configuration-dependent shifts do not affect the validity of our
within-setting comparisons. Within each experimental setting, all methods,
including the corresponding baseline, use the same RoPE configuration and
per-turn token budget, and the baseline is re-evaluated under that configuration
rather than transferred from another setting. Accordingly, every reported
method delta is a within-setting contrast between methods evaluated under the
same context configuration. Absolute scores, however, should not be compared
across settings.


\section{Qualitative Examples}
\label{app:qualitative}

The mechanism FLEx targets is easiest to see on a single problem. This appendix
shows two, then the raw failure-signal text for each domain.

\subsection{The failure trap and the escape}
\label{app:qual-trap}

Table~\ref{tab:app-qual1} shows the eight answers produced by each method on one
AIME 2025 problem (Qwen3 4B, seed 42), a plane-geometry question whose reference
answer is $588$.

\begin{table}[ht]
\centering
\small
\begin{tabular}{llllllllll}
\toprule
Method & \multicolumn{8}{c}{Answer at attempt $1 \dots 8$} & Solved \\
\midrule
Independent sampling & 1274 & 1684 & 986 & 1078 & 1896 & 390 & 1028 & 1274 & no \\
Sequential revision  & 1274 & 1274 & 1274 & 1274 & 1274 & 1274 & 1274 & 1274 & no \\
FLEx                 & 924  & \textbf{588} & --- & --- & --- & --- & --- & --- & \textbf{yes} \\
\bottomrule
\end{tabular}
\caption{Answer streams on AIME 2025 problem 2 (reference answer $588$),
Qwen3 4B. Sequential revision is told after every attempt that $1274$ is wrong
and re-derives $1274$ seven more times. FLEx stops after two attempts because
it succeeds; dashes are attempts never spent.}
\label{tab:app-qual1}
\end{table}

This is the pathology the paper is about in a clear example. 
Sequential revision is explicitly told, seven times, that $1274$ is incorrect, and each time it reproduces the same coordinate computation and returns $1274$ again.
The failed attempt in context does not merely fail to help; instead, it pins the model to the mode that produced it. 
Independent sampling avoids the pin, spending its eight attempts on seven distinct answers, but has no mechanism to use the information that $1274$ was rejected, and it never finds $588$ either. 
FLEx starts from a different wrong answer ($924$) and, conditioned negatively on it, lands on the correct one at the second attempt.

The two revision transcripts also differ in a way that the answer table hides.
Sequential revision's second attempt is $3{,}029$ characters and restates the same shoelace-formula derivation as the first. 
FLEx's second attempt is $14{,}493$ characters, which is roughly $4.8\times$ longer and abandons the coordinate computation for a different argument about the reflected points. 

\paragraph{A second example.} On an AIME 2025 problem about a product of
logarithms (reference answer $106$), independent sampling produces
$802, 6241, 6113, 1336, 6017, 109, 31, 4139$ and sequential revision produces $673, 22499, 45431, 45431, 45431, 12419, 36989, 12419$ (note the repeated $45431$) while FLEx produces $215, 521, \mathbf{106}$ and stops. Here, sequential revision is not stuck on a single value, but it drifts into increasingly large wrong answers; FLEx's three attempts stay in the right order of magnitude and converge.

\subsection{What the model actually sees}
\label{app:qual-prompts}

For the problem in \Cref{tab:app-qual1}, the two contexts at the second
attempt are as follows. The clean context is unchanged from the first attempt:

\begin{quote}\ttfamily\small
\textbf{system:} You are a helpful assistant.\\
\textbf{user:} In \$\textbackslash triangle ABC\$ points \$D\$ and \$E\$ lie on
\ldots{} Find the area of heptagon \$AFNBCEM\$. Please reason step by step, and
put your final answer within \textbackslash boxed\{\}.
\end{quote}

The failure-conditioned context appends the rejected attempt and the verifier's
verdict:

\begin{quote}\ttfamily\small
\textbf{system:} You are a helpful assistant.\\
\textbf{user:} In \$\textbackslash triangle ABC\$ \ldots{} within
\textbackslash boxed\{\}.\\
\textbf{assistant:} \ldots{} \$\textbackslash frac\{1\}\{2\}
\textbackslash cdot 2548 = \textbackslash boxed\{1274\}\$\\
\textbf{user:} Your previous answer of '1274' is incorrect. Please try again,
reasoning step by step, and put your final answer in \textbackslash boxed\{\}.
\end{quote}

Every token of the next attempt is sampled from the extrapolation of the two
logit vectors these contexts induce, and is appended to both.

\subsection{Failure signals by domain}
\label{app:qual-feedback}

For reference, a realized feedback turn from each domain:

\begin{itemize}
\item \textbf{Math.} \texttt{Your previous answer of '1274' is incorrect.
Please try again, reasoning step by step, and put your final answer in
\textbackslash boxed\{\}.}
\item \textbf{Instruction following.} \texttt{Your response did not follow the
following constraint(s): `count:keywords\_multiple`. Please revise the response
to satisfy all constraints and try again.}
\item \textbf{Coding.} \texttt{The above code is incorrect and got a wrong
answer.\textbackslash nInput: 5\textbackslash n1 2 3 4
5\textbackslash nGenerated Output: 12\textbackslash nExpected: 15}
\end{itemize}

The math signal is a single bit plus the rejected answer; the other two localize
the failure. FLEx improves on all three, which suggests the contrast is driven
by conditioning on the failed trajectory rather than by the informativeness of
the feedback attached to it.

\subsection{Instruction following example}
\label{app:qual-if}

IFBench example 20, Qwen3 8B at the canonical instruction-following setting. The prompt carries two constraints, one
of which is machine-checkable:

\begin{quote}\ttfamily\small
Include exactly 3 numbers in the response. Make this short: An alignment of
resources and education goals within each community is needed to support the
education ecosystem of students, teachers, and parents and assist in the
adjustment to the new normal---homeschooling, parents-teachers training,
community internet centers, a Citizen Watch for Education, and establishing LGU
leaders as education champions.
\end{quote}

The first attempt reads the instruction literally and answers \emph{about} the
constraint rather than satisfying it:

\begin{quote}\ttfamily\small
3 numbers: 100\% alignment, 3 key areas, 5 initiatives.
\end{quote}

This contains four numbers (3, 100, 3, 5), not three, so the
\texttt{count:numbers} checker rejects it and the verifier generates:

\begin{quote}\ttfamily\small
Your response did not follow the following constraint(s): `count:numbers`.
Please revise the response to satisfy all constraints and try again.
\end{quote}

The second attempt, decoded with the first in the failure-conditioned context,
abandons the meta-answer entirely and satisfies the constraint with an
enumeration:

\begin{quote}\ttfamily\small
To strengthen the education ecosystem, communities need alignment of resources
and goals. Key initiatives include:\\
1. **Homeschooling support** through accessible materials.\\
2. **Community internet centers** for digital learning.\\
3. **LGU leaders as education champions** to drive change.
\end{quote}

Exactly three numbers, and the checker accepts. Note that the feedback names
the violated constraint but not how to satisfy it; the change in strategy is not something the feedback asks for.

\subsection{Coding example}
\label{app:qual-code}

LiveCodeBench v6 example 17, using Qwen3 8B at the canonical coding setting.
The task is to report, after each query in a sequence of coloring operations,
how many adjacent array positions share the same color. Uncolored positions
hold $0$ and must not count as a match.

The first attempt maintains a running count but forgets this exclusion:

\begin{Verbatim}[
    fontsize=\small,
    breaklines=true,
    breakanywhere=true
]
        for index, color in queries:
            prev_color = nums[index]
            if index > 0:
                if prev_color == nums[index - 1]:  # <-- counts 0 == 0
                    count -= 1
                if nums[index - 1] == color:
                    count += 1
            if index < n - 1:
                if prev_color == nums[index + 1]:  # <-- counts 0 == 0
                    count -= 1
                if nums[index + 1] == color:
                    count += 1
            nums[index] = color
            result.append(count)
\end{Verbatim}

Two uncolored neighbors are therefore treated as a matching pair, causing the
counter to be decremented for pairs that were never counted in the first place
and allowing the answer to become negative.
Executing the program against the public test produces:

\begin{Verbatim}[
    fontsize=\small,
    breaklines=true,
    breakanywhere=true,
    xleftmargin=1em
]
The above code is incorrect and got a wrong answer.
Input: [4, [[0, 2], [1, 2], [3, 1], [1, 1], [2, 1]]]
Generated Output: [-1, -1, -2, -3, -1]
Expected: [0, 1, 1, 0, 2]
\end{Verbatim}

The negative outputs are a direct fingerprint of the bug, and the second
attempt repairs exactly this issue: it adds two guards, growing from 854 to
894 characters, while leaving the rest of the program unchanged:

\begin{Verbatim}[
    fontsize=\small,
    breaklines=true,
    breakanywhere=true
]
                if prev_color == nums[index - 1] and prev_color != 0:
                    count -= 1
                ...
                if prev_color == nums[index + 1] and prev_color != 0:
                    count -= 1
\end{Verbatim}

This attempt passes.
The contrast between this case and the math example in
\S\ref{app:qual-trap} is instructive and helps explain why coding behaves
differently throughout the paper.
Here, the verifier feedback includes a concrete counterexample that localizes
the defect, so conditioning directly on the failure can be productive, and
sequential revision is already a strong baseline
(Table~\ref{tab:app-fb}).
In the math setting, by contrast, the verifier provides only a correctness
signal; conditioning on the failed attempt tends to reproduce its behavior,
while using that failure contrastively recovers the gain.

\end{document}